\documentclass[conference]{IEEEtran}
\usepackage{amsmath,amssymb,amsfonts,amsthm,mathtools}
\usepackage{graphicx}
\usepackage{xcolor}
\usepackage{subcaption}
\usepackage{tikz}
\usetikzlibrary{positioning,arrows.meta,fit}
\usepackage{cite}
\usepackage{url}

\newcommand{\chg}[1]{\textcolor{black}{#1}} 
\newcommand{\bC}{\mathbf{C}}
\newcommand{\bX}{\mathbf{X}}
\newcommand{\bZ}{\mathbf{Z}}
\newcommand{\bW}{\mathbf{W}}
\newcommand{\bH}{\mathbf{H}}
\newcommand{\cH}{\mathcal{H}}
\newcommand{\cO}{\mathcal{O}}

\newtheorem{definition}{Definition}
\newtheorem{theorem}{Theorem}

\begin{document}

\title{Transferability of Spatiotemporal coVariance Neural Networks for Multiscale fMRI Analysis}

\author{
\IEEEauthorblockN{Saurabh Sihag\IEEEauthorrefmark{1},
Andrea Cavallo\IEEEauthorrefmark{3},
Yucheng Zhu\IEEEauthorrefmark{4},
Elvin Isufi\IEEEauthorrefmark{3},
Gonzalo Mateos\IEEEauthorrefmark{2},
Alejandro Ribeiro\IEEEauthorrefmark{5}}
\IEEEauthorblockA{\IEEEauthorrefmark{1}University at Albany, SUNY, Albany, NY, USA}
\IEEEauthorblockA{\IEEEauthorrefmark{4}University of Maryland, College Park, MD, USA}
\IEEEauthorblockA{\IEEEauthorrefmark{2}University of Rochester, Rochester, NY, USA}
\IEEEauthorblockA{\IEEEauthorrefmark{3}Delft University of Technology, Delft, The Netherlands}
\IEEEauthorblockA{\IEEEauthorrefmark{5}University of Pennsylvania, Philadelphia, PA, USA}
}

\maketitle

\begin{abstract}
Brain activity measured with functional magnetic resonance imaging (fMRI) can be represented at multiple spatial resolutions via different brain atlases. However, machine learning models are typically designed for a single resolution and cannot process data at other resolutions. We investigate the transference of spatiotemporal coVariance neural networks (STVNNs) across multiscale blood oxygenation level--dependent (BOLD) activity. STVNNs process multivariate time series using polynomials of the spatial covariance matrix combined with temporal convolutions. Because their number of learnable parameters does not depend on the number of regions, an STVNN trained at one resolution can be applied at any other resolution without retraining. Leveraging graphon theory, we show that if the multiscale data and their covariance matrices are discretizations of a common continuous limit, the outputs of an STVNN applied at resolutions $m_1$ and $m_2$ are close, with a bound that decays as $\mathcal{O}\big(m_1^{-(3\zeta/2-1)} + m_2^{-(3\zeta/2-1)}\big)$ for $\zeta\in(2/3,1]$. On resting-state fMRI from the Human Connectome Project, an STVNN trained to forecast BOLD activity at one resolution retained its performance when transferred to other resolutions, and region-level associations between forecasting error and age persisted across scales. These results motivate forecasting errors obtained from STVNNs as candidate biomarkers robust to the choice of brain atlas.
\end{abstract}


\section{Introduction}
Functional MRI (fMRI) measures blood oxygen level-dependent (BOLD) signals that reflect brain activity over time. In practice, BOLD activity is summarized over brain regions defined by an atlas~\cite{roland1994brain}, and numerous atlases exist that partition the brain at different spatial resolutions~\cite{schaefer2018local}. The same fMRI scan can therefore be represented as multivariate time series of different dimensionalities (from a few dozen to over a thousand regions), with potentially redundant information across resolutions.

Machine learning models in existing studies on fMRI are typically tied to a fixed feature set, i.e., their learnable parameters and findings depend on the spatial dimensions of the dataset\chg{~\cite{khosla2019machine}}. In this scenario, the conclusions or insights may depend on the choice of brain atlas \chg{because} a model trained at one resolution must be re-designed and re-trained to analyze data at another resolution. However, a model that transfers across spatial resolutions offers two advantages: \textit{(i)} it reduces dependence on a particular brain atlas, supporting robust scientific findings and flexibility in choosing the spatial scale of the analysis; and \textit{(ii)} it allows learned parameters to be reused for data at different resolutions, improving computational and data efficiency. This paper focuses on the key challenge of learning representations that connect information across spatial resolutions and \chg{characterizing} when the outputs of such a model are consistent across scales.

\chg{A covariance} matrix derived from regional BOLD signals provides a natural representation of spatial information within fMRI. Covariance (or correlation) between regional time series is the basis of resting-state functional connectivity~\cite{smith2011network}, which is \chg{arguably} the most widely used representation of the functional connectome in network neuroscience~\cite{bullmore2009complex}. Viewing the covariance matrix as a graph, whose nodes are brain regions and whose edge weights are pairwise covariances, provides an interpretable model of brain organization that is available at any spatial resolution. These observations position graph-based learning on covariance matrices as a promising approach for models that operate across spatial resolutions\chg{~\cite{sihag2026learning}}.

Graph convolutional \chg{neural networks (GCNNs)} are natural candidates for multiscale information processing, since graph convolutions \chg{admit parameterizations} that do not depend on the number of nodes~\cite{ruiz2020graphon}. Existing studies have established the \chg{stability} of \chg{GCNNs} to graph perturbations~\cite{gama2020stability} and transferability across graphs that converge to a common graphon limit~\cite{ruiz2020graphon}. In our prior work, we studied coVariance neural networks (VNNs), i.e., \chg{GCNNs} that operate on the sample covariance matrix as a graph~\cite{sihag2022covariance}, and established their transferability across datasets of different dimensionalities~\cite{sihag2024transferability}. These results, however, were restricted to static features (e.g., cortical thickness) and did not account for temporal dynamics. For multivariate time series, spatiotemporal coVariance neural networks (STVNNs)~\cite{cavallo2024spatiotemporal} combined covariance-based spatial filtering with temporal convolutions, with stability guarantees \chg{in the presence of finite sample-induced perturbations in the sample covariance matrix. All in all, the} focus of this paper is transference of STVNNs across spatial resolutions\chg{, with application to multiscale fMRI time series forecasting.}

\textbf{Contributions.} Our contributions are as follows.
\begin{itemize}
\item \emph{Transferability of STVNNs.} Using a continuous representation of multiscale data and covariance matrices, we bound the difference between outputs of an STVNN instantiated on data with $m_1$ and $m_2$ regions (Theorem~\ref{thm:transfer}).
\item \emph{Evaluation on multiscale fMRI.} Our experiments on multi-scale BOLD activity (parcellated at 114, 314, and 414 brain regions) derived from resting-state fMRI on 819 Human Connectome Project (HCP) Young Adult participants~\cite{vanessen2013wu} revealed the transference of STVNN on the forecasting task. Specifically, the model trained on data with 314 regions retained performance across scales without re-training. Our experiments further showed that region-level associations between forecasting error and age persisted across scales after transference.
\end{itemize}

\section{Spatiotemporal coVariance Neural Networks}
\label{sec:stvnn}

\subsection{Spatiotemporal data and covariance}
Consider a multivariate time series $\{\bX(t)\}_{t}$, where $\bX(t)\in\mathbb{R}^{m}$ collects the BOLD signals at $m$ brain regions at time $t$. The future BOLD activity for a brain region depends on its own temporal history as well as on activity elsewhere in the brain~\cite{liegeois2017interpreting}. We capture spatial relationships via the covariance matrix of the BOLD signals, which summarizes how regional signals vary together. The \chg{population} covariance matrix $\bC = \mathbb{E}[(\bX(t)-\boldsymbol{\mu})(\bX(t)-\boldsymbol{\mu})^\top]$\chg{, with $\boldsymbol{\mu}=\mathbb{E}[\bX(t)]$,} is unknown in practice and is estimated from the observed time series of a scan. Given $n$ time points, we use the sample covariance matrix
\begin{equation}\label{eq:samplecov}
\hat{\bC} = \frac{1}{n-1}\sum_{t=1}^{n}(\bX(t)-\bar{\mathbf{x}})(\bX(t)-\bar{\mathbf{x}})^\top,
\end{equation}
where $\bar{\mathbf{x}}$ is the sample mean, as an estimate of $\bC$. $\hat{\bC}$ is the functional connectome commonly used in network neuroscience~\cite{finn2015functional}. As in the prior work on VNNs~\cite{sihag2025disentangling}, a covariance matrix can be viewed as the adjacency matrix of an undirected, weighted graph whose nodes are brain regions and whose edge weights are pairwise covariances. The eigenvectors of the covariance matrix are the principal components of the data~\cite{abdi2010principal}, and its eigenvalues play the role of graph frequencies~\cite{ortega2018graph}. \chg{Defining $\bC$ and $\boldsymbol{\mu}$ independently of $t$ implicitly assumes that the BOLD signals are (wide-sense) stationary over the scan (a common working assumption when estimating the functional connectome).}

\noindent
\chg{\textbf{Forecasting task.} Given the $T$ most recent observations $\bX_{t-T+1:t}\coloneqq\{\bX(t-t')\}_{t'=0}^{T-1}$, the goal is to predict $\bX(t+\tau)$ for a horizon $\tau\geq 1$. Forecasting provides a direct means of evaluating whether a model captures the spatial and temporal dynamics of brain signals, and prediction errors of such models have been used to support downstream analyses, including biomarker discovery~\cite{ortegacaro2024brainlm}.}

\subsection{Spatiotemporal \chg{covariance} filters}
A \chg{covariance} filter is a polynomial in the covariance matrix, $\bH(\bC)=\sum_{k=0}^{K} h_k \bC^k$, so that $\bH(\bC)\bX$ combines information across $k$-hop covariance neighborhoods~\cite{sihag2022covariance}. To process time series, the spatiotemporal \chg{covariance} filter combines covariance powers with temporal lags~\cite{cavallo2024spatiotemporal}.
\begin{definition}[Spatiotemporal \chg{covariance} filter~\cite{cavallo2024spatiotemporal}]
Given scalar filter taps $\mathbf{h}=\{h_{kt'}\}$, $k\in\{0,\dots,K\}$, $t'\in\{0,\dots,T-1\}$, the spatiotemporal \chg{covariance} filter output at time $t$ is
\begin{equation}\label{eq:stfilter}
\bZ(t) \coloneqq \bH(\chg{\bX_{t-T+1:t}};\bC,\mathbf{h}) = \sum_{t'=0}^{T-1}\sum_{k=0}^{K} h_{kt'}\, \bC^{k}\, \bX(t-t').
\end{equation}
\end{definition}
\chg{That is, the filter output at time $t$ depends on the window $\bX_{t-T+1:t}$ of the $T$ most recent observations.} The inner sum in~\eqref{eq:stfilter} is a spatial convolution over the covariance graph, and the outer sum is a temporal convolution over the past $T$ observations~\cite{cavallo2024spatiotemporal}. In practice, the filter operates on the sample covariance, i.e., $\bC$ in~\eqref{eq:stfilter} is replaced by $\hat{\bC}$ in~\eqref{eq:samplecov}. While STVNNs also admit online covariance updates for non-stationary data~\cite{cavallo2024spatiotemporal}, here the covariance is fixed for each scan.

\subsection{Architecture}
An STVNN stacks spatiotemporal \chg{covariance} filters followed by pointwise nonlinearities $\sigma(\cdot)$ (e.g., ReLU or $\tanh$). The $\ell$-th layer maps $\bZ^{\ell-1}$ to
\begin{equation}\label{eq:layer}
\bZ^{\ell}(t) = \sigma\big(\bH^{\ell}(\chg{\bZ^{\ell-1}_{t-T+1:t}};\bC,\mathbf{h}^{\ell})\big),\quad \ell\in\{1,\dots,L\},
\end{equation}
with $\chg{\bZ^0(t)=\bX(t)}$. As for VNNs, expressivity is increased via multiple-input multiple-output filter banks with $F$ features per layer, where the $f$-th output feature aggregates filters $\bH^{\ell}_{fg}$ applied to every input feature $g$~\cite{sihag2024transferability}. We denote the collection of all filter taps by $\cH$ and the STVNN output by $\Phi(\bX;\bC,\cH)\in\mathbb{R}^{m\times F}$\chg{, where we omit the time index for brevity}. For \chg{a} forecasting task, the final layer outputs a single feature per region, which serves as the one-step-ahead prediction $\hat{\bX}(t+1)$. Multi-step predictions can be obtained by recursively feeding predictions back as the inputs.

\noindent
\textbf{Stability to finite sample effects.} Since STVNNs operate on estimated covariances, it is desirable that their outputs be robust to estimation \chg{errors} in $\hat{\bC}$. \chg{Covariance} filters are stable to perturbations of the sample covariance matrix. \chg{Specifically, the deviation between the outputs of filters respectively using $\hat{\bC}$ and $\bC$ decays as} $\cO(1/\sqrt{n})$ in the number of samples $n$~\cite{sihag2022covariance}. Analogous guarantees hold for the stability of spatiotemporal \chg{covariance} filters and STVNNs~\cite{cavallo2024spatiotemporal}, implying robust and reproducible outputs. Owing to this result, we further consider STVNNs operating on the true covariance matrix $\bC$, with the understanding that the STVNN \chg{instantiated} on $\hat{\bC}$ yields outputs close to that for $\bC$ for sufficiently large $n$.

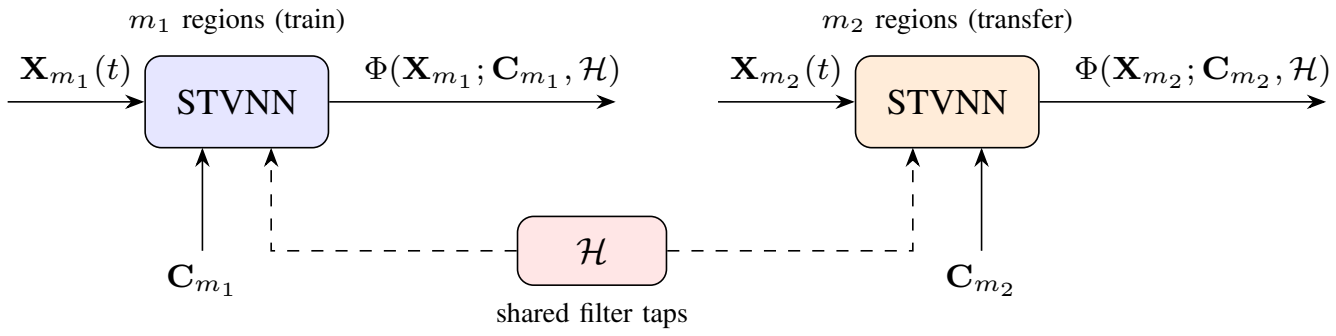
\begin{figure}[t]
\centering
\resizebox{\columnwidth}{!}{%
\begin{tikzpicture}[
  box/.style={draw, rounded corners, minimum width=1.6cm, minimum height=0.8cm, fill=blue!10, font=\small},
  par/.style={draw, rounded corners, minimum width=1.3cm, minimum height=0.6cm, fill=red!10, font=\small},
  >=Stealth, font=\footnotesize]
\node[box] (n1) at (0,0) {STVNN};
\node[box, fill=orange!15] (n2) at (6.2,0) {STVNN};
\node[par] (H) at (3.1,-1.3) {$\cH$};
\node[below=0.02cm of H, font=\scriptsize] {shared filter taps};
\draw[->] (-2.0,0) -- node[above]{$\bX_{m_1}(t)$} (n1.west);
\draw[->] (n1.east) -- node[above, xshift=5pt]{$\Phi(\bX_{m_1};\bC_{m_1},\cH)$} ++(2.5,0);
\draw[->] (4.2,0) -- node[above]{$\bX_{m_2}(t)$} (n2.west);
\draw[->] (n2.east) -- node[above, xshift=5pt]{$\Phi(\bX_{m_2};\bC_{m_2},\cH)$} ++(2.5,0);
\draw[->] (-0.3,-1.3) node[below]{$\bC_{m_1}$} -- (-0.3,-0.4);
\draw[->] (6.5,-1.3) node[below]{$\bC_{m_2}$} -- (6.5,-0.4);
\draw[->, dashed] (H.west) -| (0.3,-0.4);
\draw[->, dashed] (H.east) -| (5.9,-0.4);
\node[font=\scriptsize] at (0,0.7) {$m_1$ regions (train)};
\node[font=\scriptsize] at (6.2,0.7) {$m_2$ regions (transfer)};
\end{tikzpicture}}
\caption{STVNNs are scale-free models, i.e., filter taps $\cH$ learned at resolution $m_1$ can be reused at resolution $m_2$ by replacing the covariance matrix, without re-training. Theorem~\ref{thm:transfer} bounds the difference between the two outputs.}
\label{fig:overview}
\end{figure}

\noindent
\textbf{Scale-free property.} The filter taps $h_{kt'}$ in~\eqref{eq:stfilter} are scalars and their number, $(K+1)T$ per filter, does not depend on $m$. To make the spatial resolution explicit, we henceforth use the subscript $m$ to denote quantities associated with a parcellation of the brain into $m$ regions: $\bX_m(t)\in\mathbb{R}^{m}$ denotes the BOLD signals at time $t$, $\bX_m$ the corresponding time series, and $\bC_m\in\mathbb{R}^{m\times m}$ its covariance matrix. For two resolutions $m_1$ and $m_2$ (e.g., two atlases applied to the same scan), given $\cH$ learned from data $\bX_{m_1}$ with covariance $\bC_{m_1}$, the same STVNN can process data $\bX_{m_2}$ with covariance $\bC_{m_2}\in\mathbb{R}^{m_2\times m_2}$ by simply replacing $\bC_{m_1}$ with $\bC_{m_2}$. This makes STVNNs reusable across multiscale datasets. Fig.~\ref{fig:overview} illustrates this \chg{so-termed scale-free} property. The question we address next is \emph{when} the outputs $\Phi(\bX_{m_1};\bC_{m_1},\cH)$ and $\Phi(\bX_{m_2};\bC_{m_2},\cH)$ are close.

\section{Transferability of STVNNs}
\label{sec:transfer}
Since $\Phi(\bX_{m_1};\bC_{m_1},\cH)$ and $\Phi(\bX_{m_2};\bC_{m_2},\cH)$ have different dimensions when $m_1\neq m_2$, a direct mathematical comparison is not meaningful. Following~\cite{sihag2024transferability}, we compare them through continuous representations on a common domain.

\subsection{Continuous representations}\label{sec:contrep}
For an $m$-dimensional vector $\mathbf{x}=[x_1,\dots,x_m]^\top$, we define the \chg{piecewise constant} step function $y_{\mathbf{x}}:[0,1]\to\mathbb{R}$ with $y_{\mathbf{x}}(u)=x_i$ for $u\in U_i$, where $\{U_i\}_{i=1}^m$ partitions $[0,1]$ as $U_1=[0,\rho_1]$, $U_i=(\rho_{i-1},\rho_i]$, with
\begin{equation}\label{eq:rho}
\rho_i \coloneqq \frac{1}{\mathrm{tr}(\bC_m)}\sum_{j=1}^{i}[\bC_m]_{jj}.
\end{equation}
Thus, the length of interval $U_i$ is proportional to the variance of region $i$. Similarly, the covariance matrix is represented by $\bW_{\bC_m}:[0,1]^2\to\mathbb{R}$, with $\bW_{\bC_m}(u,v)=[\bC_m]_{ij}$ for $u\in U_i$, $v\in U_j$. Applying this mapping to each time sample $\bX_m(t)$ yields a continuous representation of the time series, and applying it to each column of the STVNN output yields $y_{m}[f]$, the continuous representation of the $f$-th output feature. The discrete and continuous representations are operationally interchangeable, i.e., the vector can be recovered from its continuous step function representation and vice versa.

\subsection{Graphon limits}\label{sec:graphon}
A graphon is a bounded, symmetric, measurable function $\bW:[0,1]^2\to[-1,1]$ and is the limit object of sequences of dense graphs as the number of nodes grows~\cite{lovasz2012large}. Covariance matrices are typically dense, and a sequence $\{\bC_m\}$ (scaled, e.g., to unit maximum eigenvalue) is convergent if it is Cauchy in the cut distance, in which case $\{\bW_{\bC_m}\}$ converges to a graphon $\bW$~\cite{sihag2024transferability,lovasz2012large}. In the multiscale fMRI setting, the parcellation at $m$ regions is viewed as a discretization of a common continuous model. Specifically, the covariance at resolution $m$ is a realization of $\bW$, and the data at resolution $m$ is a realization of a limit time series $\{\xi(\cdot,t)\}_t$, where $\xi(\cdot,t):[0,1]\to\mathbb{R}$ is a continuous-space signal at time $t$, of which the step function representing $\bX_m(t)$ is a discretization. The STVNN instantiated on the limit, $\Phi(\xi;\bW,\cH)$, is defined by replacing matrix powers with graphon integral operators~\cite{ruiz2020graphon}.

\subsection{Problem formulation}\label{sec:problem}
With the continuous representations and the graphon limit in place, transferability can be stated as a comparison \chg{of the outputs} on the common domain $[0,1]$. Let $y[f]$ denote the $f$-th output feature of the STVNN on the limit, $\Phi(\xi;\bW,\cH)$. \chg{For convenience, we omit the time dependency of $y[f]$, $y_{m_1}[f]$, and $y_{m_2}[f]$.} Given STVNN outputs $\Phi(\bX_{m_1};\bC_{m_1},\cH)$ and $\Phi(\bX_{m_2};\bC_{m_2},\cH)$, we aim to characterize $\vartheta>0$, such that $\|y_{m_1}[f]-y_{m_2}[f]\|_2\leq\vartheta$ for all $f\in\{1,\dots,F\}$.

\subsection{Main result}\label{sec:main}
We adopt the assumptions of~\cite{sihag2024transferability}, adapted to time series:
\begin{itemize}
\item[A1)] ($(\Omega,\zeta)$-dominance) There exist $\Omega,\zeta>0$ such that $\max_j[\bC_m]_{jj}/\mathrm{tr}(\bC_m)\leq \Omega/m^{\zeta}$ for all $m$, i.e., variance is not concentrated in a few regions.
\item[A2)] (Lipschitz graphon) $|\bW(u_1,v_1)-\bW(u_2,v_2)|\leq \alpha_1(|u_1-u_2|+|v_1-v_2|)$.
\item[A3)] \chg{(Covariance matrices as discretizations of graphon.)} $\bW_{\bC_m}(\rho_i,\rho_j)=\bW(\rho_i,\rho_j)$, with $\rho_i$ in~\eqref{eq:rho}\chg{, for all $m$, including $m_1$ and $m_2$}.
\item[A4)] (Lipschitz inputs) For every $t$, \chg{the limit signal $\xi(\cdot,t)$ is $\alpha_2$-Lipschitz on $[0,1]$, and $[\bX_m(t)]_i=\xi(\rho_i,t)$ for all $m$}.
\item[A5)] (Lipschitz filters) For every lag $t'$, the frequency response $h_{t'}(\lambda)=\sum_{k}h_{kt'}\lambda^k$ is $\alpha_3$-Lipschitz, and $|h_{t'}(\lambda)|\leq 1$.
\end{itemize}
\noindent
\chg{Assumption A3 formalizes what it means for the covariance matrices at different resolutions to be discretizations of a common continuous model. Specifically, assumption A3 states that the continuous representations of $\bC_{m_1}$ and $\bC_{m_2}$ both sample the same graphon $\bW$. Together with A1 and A2, this implies that $\bW_{\bC_{m}}$ converges to $\bW$ as $m$ grows, so that $\{\bW_{\bC_{m_1}},\bW_{\bC_{m_2}}\}$ are members of a sequence converging to $\bW$. }

\begin{theorem}[Transferability of STVNNs]\label{thm:transfer}
Consider STVNNs $\Phi(\bX_{m_1};\bC_{m_1},\cH)$ and $\Phi(\bX_{m_2};\bC_{m_2},\cH)$ with $L$ layers, $F$ features per layer, and $T$ temporal taps per filter, and $1$-Lipschitz nonlinearity $\sigma$ with $\sigma(0)=0$. Under assumptions A1--A5, for all $f\in\{1,\dots,F\}$,
\begin{equation}\label{eq:bound}
\|y_{m_1}[f]-y_{m_2}[f]\|_2 \leq L\,(FT)^{L}\,\alpha\,\epsilon(\Omega,\zeta,m_1,m_2),
\end{equation}
where $\alpha=\alpha_1(\alpha_3+\beta)+\alpha_2$ for some constant $\beta>0$, $\zeta\in(2/3,1]$, and
\begin{equation}
\epsilon(\Omega,\zeta,m_1,m_2) \coloneqq \Omega^{3/2}\left(\frac{1}{m_1^{3\zeta/2-1}}+\frac{1}{m_2^{3\zeta/2-1}}\right).
\end{equation}
\end{theorem}
\begin{proof}[Proof sketch]
Since \chg{an STVNN on data at a discrete spatial resolution is a discretization} of the limit STVNN, we obtain $\vartheta$ by bounding the distance between STVNN on data with $m_1$ or $m_2$ spatial resolution and the STVNN instantiated on the continuous limit objects, and then applying the triangle inequality. For a single lag $t'$, the inner sum in~\eqref{eq:stfilter} is a \chg{covariance} filter, whose output on $\bC_m$ differs from that of the corresponding graphon filter on $\bW$ by at most $\alpha\,\Omega^{3/2}m^{-(3\zeta/2-1)}$ by~\cite[Theorem~2]{sihag2024transferability}, under A1--A5. The temporal sum adds at most $T$ such terms, and the multi-feature filter bank adds $F$ terms per output feature. Propagating the error through $L$ layers with $1$-Lipschitz $\sigma$ yields $\|y_{m}[f]-y[f]\|_2\leq L(FT)^L\alpha\,\Omega^{3/2}m^{-(3\zeta/2-1)}$, and the triangle inequality between $m=m_1$ and $m=m_2$ gives~\eqref{eq:bound}.
\end{proof}

\begin{figure*}[t]
\centering
\begin{subfigure}[b]{0.38\textwidth}
\includegraphics[width=\linewidth]{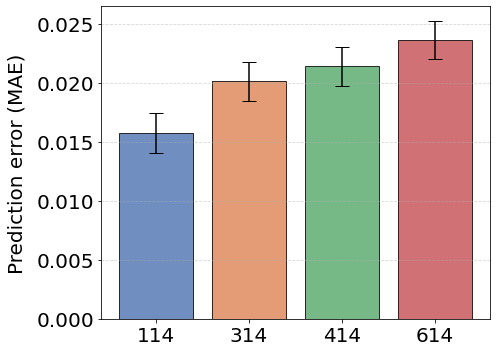}
\caption{}
\end{subfigure}\hspace{1.5cm}
\begin{subfigure}[b]{0.45\textwidth}
\includegraphics[width=\linewidth]{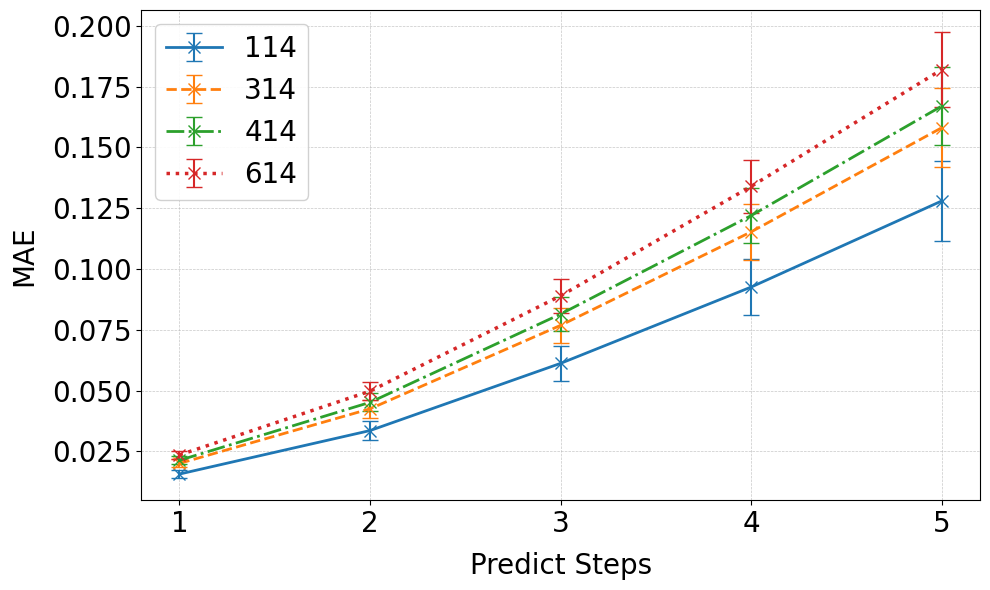}
\caption{}
\end{subfigure}
\caption{Transferability of forecasting performance. STVNNs trained on 314-region data are evaluated at 114, 314, 414, and 614 regions without re-training. (a) One-step-ahead \chg{mean absolute error (MAE)}. (b) MAE versus prediction horizon (1--5 steps). Error bars denote standard deviation across participants. \chg{After transference, the error at every resolution remains close to that at the training resolution and follows the same trend across horizons.}}
\label{fig:mae}
\end{figure*}

\noindent
\textbf{Discussion.} Theorem~\ref{thm:transfer} implies that the outputs of an STVNN instantiated at two resolutions converge as $m_1$ and $m_2$ grow, provided that the multiscale data are discretizations of a common continuous model. Hence, an STVNN trained at one resolution is expected to retain its performance, and its region-level outputs to remain consistent, when transferred to another resolution. The bound loosens with $L$, $F$, and $T$, consistent with transferability results for \chg{GCNNs}~\cite{ruiz2020graphon} and VNNs~\cite{sihag2024transferability}, suggesting that deeper architectures and longer temporal windows trade transferability for expressivity. Theorem~\ref{thm:transfer} is stated for ensemble covariances. In practice, STVNNs operate on sample covariances, and combining~\eqref{eq:bound} with the  stability bound in~\cite{sihag2022covariance,cavallo2024spatiotemporal}  shows that the gap between empirically transferred STVNNs is controlled by both the spatial resolutions and the number of observed time points.

\section{Experiments}
\label{sec:experiments}

\subsection{Multiscale HCP fMRI data}
We use BOLD activity derived from the resting-state fMRI from $819$ participants of the HCP Young Adult (S1200) release~\cite{vanessen2013wu} (available at~\cite{tipnis2022derived}). For each participant, BOLD time series from the first resting-state session (REST1, left-to-right phase encoding) were available at four spatial resolutions of the Schaefer's cortical atlas~\cite{schaefer2018local} at 100, 300, 400, and 600 parcels with 14 subcortical regions, yielding datasets with $m\in\{114, 314, 414, 614\}$ regions. Global signal regression was applied to reduce noise. The time series were z-score normalized before being \chg{fed} to the model, and predictions were rescaled to the original units before computing errors.

\subsection{Transferability of forecasting performance}
\noindent
\textbf{Task.} We consider the forecasting task \chg{defined in Section~\ref{sec:stvnn}-A}, for horizons $\tau\in\{1,\dots,5\}$.

\noindent
\textbf{Setup.} We trained a single STVNN on the 314-region data of a randomly selected participant (HCP ID 552241) for one-step-ahead prediction ($\tau=1$), and predictions for $\tau>1$ were obtained recursively. The first 20\% of the time series was used for training and the remaining 80\% for testing. The model has $L=3$ layers with $24$ and $49$ hidden features and a single output feature, temporal window $T=3$, and covariance filter order $K=2$. Hyperparameters were tuned with Optuna~\cite{akiba2019optuna}. Training used a batch size of 1 (single time step), learning rate $1.175\times10^{-3}$, and 50 epochs, retaining the best-performing epoch. Experiments were run on one NVIDIA A100 GPU.

\noindent
\textbf{Evaluation.} The trained STVNN was evaluated, with all filter taps fixed, on the test portion (last 80\%) of the time series of all 819 participants, at the training resolution of 314 regions and after transference to 114, 414, and 614 regions by replacing the input time series and covariance. For each participant and resolution, the covariance matrix was the sample covariance~\eqref{eq:samplecov} estimated from the first 20\% of their time series of that participant's scan. For each participant and horizon $\tau\in\{1,\dots,5\}$, we computed the \chg{mean absolute error (MAE)} across all predicted time steps and regions, and we report the mean and standard deviation across participants.

\noindent
\textbf{Results.} Figure~\ref{fig:mae} reports the forecasting MAE at each resolution. At the training resolution, the one-step-ahead MAE is $0.0201\pm0.0017$ \chg{(Fig.~\ref{fig:mae}(a))}. The standard deviation across participants is small relative to the mean, indicating that the STVNN trained on one participant captures patterns of BOLD dynamics shared across individuals rather than overfitting to the training participant. After transference, the one-step-ahead MAE is $0.0157$, $0.0214$, and $0.0236$ at 114, 414, and 614 regions, respectively, i.e., within about 22\% of the error at the training resolution, with comparable variability across participants. As expected, the error grows with the prediction horizon at every resolution, and the trends at the transferred resolutions closely follow that at the training resolution (Fig.~\ref{fig:mae}(b)). Coarser parcellations yielded lower forecasting error across all scales. Overall, the forecasting performance of an STVNN trained at 314 regions was retained when transferred across spatial scales, in agreement with Theorem~\ref{thm:transfer}. Such an experiment is not feasible for a model whose learnable parameters are tied to the number of brain regions.

\begin{figure}[t]
\centering
\begin{subfigure}[b]{0.32\columnwidth}
\includegraphics[width=\linewidth]{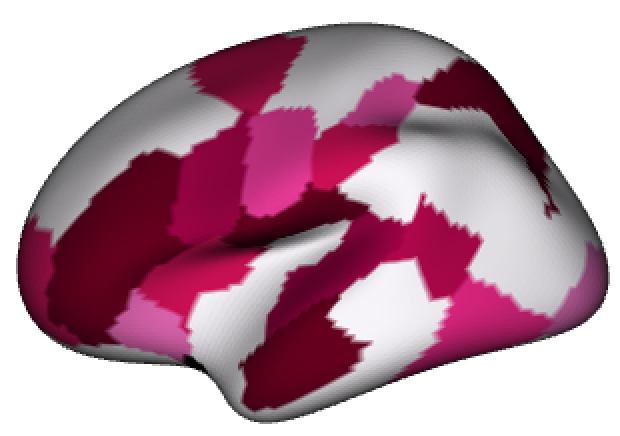}
\caption{114 regions}
\end{subfigure}\hfill
\begin{subfigure}[b]{0.32\columnwidth}
\includegraphics[width=\linewidth]{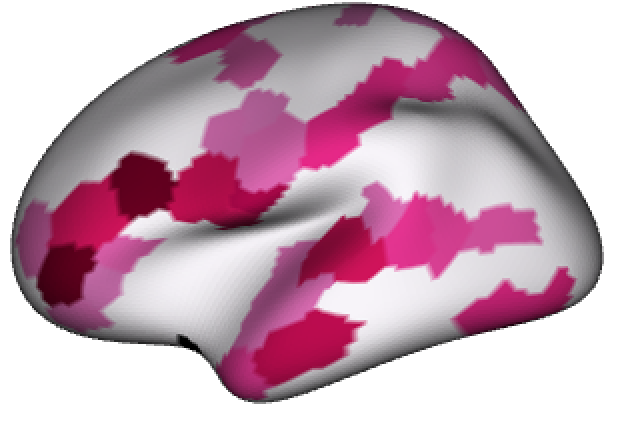}
\caption{314 regions}
\end{subfigure}\hfill
\begin{subfigure}[b]{0.32\columnwidth}
\includegraphics[width=\linewidth]{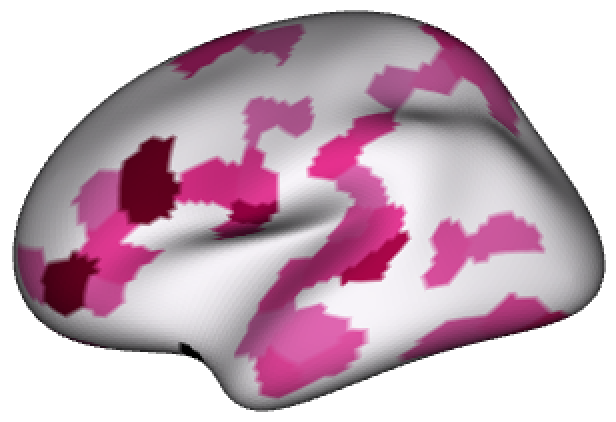}
\caption{414 regions}
\end{subfigure}
\caption{Associations between age and regional 5-step-ahead MAE for the STVNN trained at 314 regions and transferred to 114 and 414 regions. Maps show $-\log$(FDR-corrected $p$-value) for regions with FDR-corrected $p<0.005$.}
\label{fig:age}
\end{figure}

\subsection{Transferability of associations with age}
We next examined whether a downstream statistical association derived from STVNN outputs persisted across scales after transference. For each participant and region, we computed the MAE of the 5-step-ahead prediction over the test portion of the scan, yielding a region-level error profile per participant. At each resolution, we computed the Pearson correlation between regional MAE and age across participants and corrected for multiple comparisons across regions using the false discovery rate (FDR)~\cite{benjamini1995controlling}.

\noindent
\textbf{Results.} Figure~\ref{fig:age} displays $-\log$(FDR-corrected $p$-values) on the cortical surface for regions with FDR-corrected $p<0.005$, at the native 314-region resolution and after transference to 114 and 414 regions. Significant associations between forecasting error and age were detected at all resolutions. Similar regions on the cortical surface were highlighted consistently across all resolutions, indicating that age-related associations remained detectable after transference from the 314-region data to other resolutions. Analogously to the cross-validation of anatomical interpretability across scales for VNNs in~\cite{sihag2024transferability}, transferability enables region-level findings of STVNNs to be cross-validated across atlases with no re-training.

\section{Conclusions}
We have studied the transferability of spatiotemporal coVariance neural networks across spatial resolutions. STVNNs are scale-free across space, allowing them to process data of arbitrary spatial dimensionality. Our theoretical results have established that the difference between the outputs of an STVNN instantiated at two resolutions is bounded and vanishes as the resolutions grow, provided the multiscale data are discretizations of a common continuous model. On multiscale resting-state fMRI from the HCP, an STVNN trained for BOLD forecasting on a single participant at 314 regions retained its performance at other spatial resolutions. These findings motivate further investigation of forecasting errors as atlas-robust biomarkers and of STVNNs as a tool for comparing the information content across spatial scales.

\section*{Acknowledgment}
Data were provided by the Human Connectome Project, WU-Minn Consortium (Principal Investigators: David Van Essen and Kamil Ugurbil; 1U54MH091657) funded by the 16 NIH Institutes and Centers that support the NIH Blueprint for Neuroscience Research; and by the McDonnell Center for Systems Neuroscience at Washington University. BOLD activity data were downloaded from~\cite{tipnis2022derived}. \chg{This work was supported in part by the TU Delft AI Labs programme, NWO OTP GraSPA proposal \#19497, NWO VENI proposal 222.032, and by the SURE-AI Centre grant \#357482, Research Council of Norway.}

\bibliographystyle{IEEEtran}
\bibliography{refs}

@article{roland1994brain,
  author  = {Roland, Per E. and Zilles, Karl},
  title   = {Brain atlases--a new research tool},
  journal = {Trends in Neurosciences},
  volume  = {17},
  number  = {11},
  pages   = {458--467},
  year    = {1994}
}

@article{schaefer2018local,
  author  = {Schaefer, Alexander and Kong, Ru and Gordon, Evan M. and Laumann, Timothy O. and Zuo, Xi-Nian and Holmes, Avram J. and Eickhoff, Simon B. and Yeo, B. T. Thomas},
  title   = {Local-global parcellation of the human cerebral cortex from intrinsic functional connectivity {MRI}},
  journal = {Cerebral Cortex},
  volume  = {28},
  number  = {9},
  pages   = {3095--3114},
  year    = {2018}
}

@article{smith2011network,
  author  = {Smith, Stephen M. and Miller, Karla L. and Salimi-Khorshidi, Gholamreza and Webster, Matthew and Beckmann, Christian F. and Nichols, Thomas E. and Ramsey, Joseph D. and Woolrich, Mark W.},
  title   = {Network modelling methods for {FMRI}},
  journal = {NeuroImage},
  volume  = {54},
  number  = {2},
  pages   = {875--891},
  year    = {2011}
}

@article{bullmore2009complex,
  author  = {Bullmore, Ed and Sporns, Olaf},
  title   = {Complex brain networks: Graph theoretical analysis of structural and functional systems},
  journal = {Nature Reviews Neuroscience},
  volume  = {10},
  number  = {3},
  pages   = {186--198},
  year    = {2009}
}

@inproceedings{ruiz2020graphon,
  author    = {Ruiz, Luana and Chamon, Luiz F. O. and Ribeiro, Alejandro},
  title     = {Graphon neural networks and the transferability of graph neural networks},
  booktitle = {Proc. Advances in Neural Information Processing Systems},
  volume    = {33},
  pages     = {1702--1712},
  year      = {2020}
}

@article{gama2020stability,
  author  = {Gama, Fernando and Bruna, Joan and Ribeiro, Alejandro},
  title   = {Stability properties of graph neural networks},
  journal = {IEEE Transactions on Signal Processing},
  volume  = {68},
  pages   = {5680--5695},
  year    = {2020}
}

@inproceedings{sihag2022covariance,
  author    = {Sihag, Saurabh and Mateos, Gonzalo and McMillan, Corey and Ribeiro, Alejandro},
  title     = {{coVariance} neural networks},
  booktitle = {Proc. Advances in Neural Information Processing Systems},
  volume    = {35},
  pages     = {17003--17016},
  year      = {2022}
}

@article{sihag2024transferability,
  author  = {Sihag, Saurabh and Mateos, Gonzalo and McMillan, Corey and Ribeiro, Alejandro},
  title   = {Transferability of {coVariance} neural networks},
  journal = {IEEE Journal of Selected Topics in Signal Processing},
  volume  = {18},
  number  = {2},
  pages   = {199--215},
  year    = {2024}
}

@inproceedings{cavallo2024spatiotemporal,
  author    = {Cavallo, Andrea and Sabbaqi, Mohammad and Isufi, Elvin},
  title     = {Spatiotemporal covariance neural networks},
  booktitle = {Proc. Joint European Conference on Machine Learning and Knowledge Discovery in Databases},
  publisher = {Springer},
  pages     = {18--34},
  year      = {2024}
}

@article{vanessen2013wu,
  author  = {Van Essen, David C. and Smith, Stephen M. and Barch, Deanna M. and Behrens, Timothy E. J. and Yacoub, Essa and Ugurbil, Kamil and {WU-Minn HCP Consortium}},
  title   = {The {WU-Minn} {Human Connectome Project}: An overview},
  journal = {NeuroImage},
  volume  = {80},
  pages   = {62--79},
  year    = {2013}
}

@article{liegeois2017interpreting,
  author  = {Li{\'e}geois, Rapha{\"e}l and Laumann, Timothy O. and Snyder, Abraham Z. and Zhou, Juan and Yeo, B. T. Thomas},
  title   = {Interpreting temporal fluctuations in resting-state functional connectivity {MRI}},
  journal = {NeuroImage},
  volume  = {163},
  pages   = {437--455},
  year    = {2017}
}

@article{finn2015functional,
  author  = {Finn, Emily S. and Shen, Xilin and Scheinost, Dustin and Rosenberg, Monica D. and Huang, Jessica and Chun, Marvin M. and Papademetris, Xenophon and Constable, R. Todd},
  title   = {Functional connectome fingerprinting: Identifying individuals using patterns of brain connectivity},
  journal = {Nature Neuroscience},
  volume  = {18},
  number  = {11},
  pages   = {1664--1671},
  year    = {2015}
}

@article{sihag2025disentangling,
  author  = {Sihag, Saurabh and Mateos, Gonzalo and Ribeiro, Alejandro},
  title   = {Disentangling neurodegeneration with brain age gap prediction models: A graph signal processing perspective},
  journal = {IEEE Signal Processing Magazine},
  volume  = {42},
  number  = {4},
  pages   = {58--77},
  year    = {2025}
}

@article{abdi2010principal,
  author  = {Abdi, Herv{\'e} and Williams, Lynne J.},
  title   = {Principal component analysis},
  journal = {Wiley Interdisciplinary Reviews: Computational Statistics},
  volume  = {2},
  number  = {4},
  pages   = {433--459},
  year    = {2010}
}

@article{ortega2018graph,
  author  = {Ortega, Antonio and Frossard, Pascal and Kova{\v{c}}evi{\'c}, Jelena and Moura, Jos{\'e} M. F. and Vandergheynst, Pierre},
  title   = {Graph signal processing: Overview, challenges, and applications},
  journal = {Proceedings of the IEEE},
  volume  = {106},
  number  = {5},
  pages   = {808--828},
  year    = {2018}
}

@book{lovasz2012large,
  author    = {Lov{\'a}sz, L{\'a}szl{\'o}},
  title     = {Large Networks and Graph Limits},
  publisher = {American Mathematical Society},
  volume    = {60},
  year      = {2012}
}

@misc{tipnis2022derived,
  author       = {Tipnis, Uttara and Abbas, Kausar and Tran, Elizabeth and Amico, Enrico and Shen, Li and Kaplan, Alan D. and Go{\~n}i, Joaqu{\'i}n},
  title        = {Derived Products from {HCP-YA} {fMRI}},
  howpublished = {In Lawrence Livermore National Laboratory (LLNL) Open Data Initiative. UC San Diego Library Digital Collections},
  year         = {2022},
  doi          = {10.6075/J0C24WMW},
  url          = {https://doi.org/10.6075/J0C24WMW}
}

@inproceedings{ortegacaro2024brainlm,
  author    = {Ortega Caro, Josue and de Oliveira Fonseca, Antonio Henrique and Rizvi, Syed A. and Rosati, Matteo and Averill, Christopher and Cross, James L. and Mittal, Prateek and Zappala, Emanuele and Dhodapkar, Rahul M. and Abdallah, Chadi and others},
  title     = {{BrainLM}: A foundation model for brain activity recordings},
  booktitle = {Proc. International Conference on Learning Representations},
  volume    = {2024},
  pages     = {565--576},
  year      = {2024}
}

@inproceedings{akiba2019optuna,
  author    = {Akiba, Takuya and Sano, Shotaro and Yanase, Toshihiko and Ohta, Takeru and Koyama, Masanori},
  title     = {Optuna: A next-generation hyperparameter optimization framework},
  booktitle = {Proceedings of the 25th ACM SIGKDD International Conference on Knowledge Discovery \& Data Mining},
  pages     = {2623--2631},
  year      = {2019}
}

@article{benjamini1995controlling,
  author  = {Benjamini, Yoav and Hochberg, Yosef},
  title   = {Controlling the false discovery rate: A practical and powerful approach to multiple testing},
  journal = {Journal of the Royal Statistical Society: Series B (Methodological)},
  volume  = {57},
  number  = {1},
  pages   = {289--300},
  year    = {1995}
}

@article{khosla2019machine,
  author  = {Khosla, Meenakshi and Jamison, Keith and Ngo, Gia H. and Kuceyeski, Amy and Sabuncu, Mert R.},
  title   = {Machine learning in resting-state {fMRI} analysis},
  journal = {Magnetic Resonance Imaging},
  volume  = {64},
  pages   = {101--121},
  year    = {2019}
}

@article{sihag2026learning,
  author       = {Sihag, Saurabh and Cavallo, Andrea and Isufi, Elvin and Mateos, Gonzalo and Ribeiro, Alejandro},
  title        = {Learning with covariance matrices: Principal component analysis meets learning with graphs},
  journal = {IEEE Signal Processing Magazine (accepted for publication)}
}

\end{document}